\documentclass[11pt]{article}

\PassOptionsToPackage{hyperfootnotes=false}{hyperref}
\usepackage[preprint]{acl}

\usepackage{times}
\usepackage{latexsym}

\usepackage[T1]{fontenc}

\usepackage[utf8]{inputenc}

\usepackage{microtype}

\usepackage{inconsolata}

\usepackage{graphicx}

\usepackage{booktabs}
\usepackage{multirow}
\usepackage{array}

\usepackage{amsmath}
\usepackage[skins,breakable]{tcolorbox}
\usepackage{enumitem}
\usepackage{float}
\usepackage{listings}

\title{Paradigm Bias in Code Generation: Diagnosing and Mitigating the Iterative-Recursive Asymmetry in LLMs with LRLBench}

\author{
  \textbf{Ishaan Bansal}\textsuperscript{1}\thanks{Equal contribution.
  Emails (in author order):
  \texttt{ishaan\_b@ece.iitr.ac.in},
  \texttt{atharv\_g@ece.iitr.ac.in},
  \texttt{pratham\_s@me.iitr.ac.in},
  \texttt{shivank\_g@mfs.iitr.ac.in},
  \texttt{vihan@raeth.ai}.
  Code and data are available at \url{https://github.com/vlgiitr/LRLBench}.}\quad
  \textbf{Atharv Gupta}\textsuperscript{1,*}\quad
  \textbf{Pratham Singla}\textsuperscript{1}\\
  \textbf{Shivank Garg}\textsuperscript{1}\quad
  \textbf{Vihan Singh}\textsuperscript{2}\\
  \normalfont\textsuperscript{1}Indian Institute of Technology Roorkee\\
  \normalfont\textsuperscript{2}Raeth AI Labs
}

\begin{document}
\maketitle
\begin{abstract}
Most non-trivial programming tasks admit multiple solution paradigms, such as recursion and iteration, yet whether LLMs command them equally is largely uncharacterized; we study iteration versus recursion, where the CS education literature establishes recursion as the harder paradigm for humans. A model that silently favors one paradigm ignores refactoring requests and violates codebase conventions. Existing benchmarks score pass@k without constraining the generated paradigm, leaving any asymmetry invisible. We introduce \textbf{LRLBench}, containing 3{,}000 competitive-programming problems each paired with an execution-verified iterative and recursive reference solution. We separate program comprehension (output tracing) from production (paradigm-conditioned generation). Across three open-weight models from 4B to 31B, tracing accuracy agrees within 3pp, but during code generation pass@1 on a 1{,}000 problem held-out split trails by 6.9--10.1pp under recursion, including for GLM~5.1 (generation). Therefore, we identify a comprehension-production dissociation in LLMs. We use abstract syntax tree (AST) checks on two models' outputs and find about 29\% full adherence to recursion versus 86--93\% to iteration. On Fine-tuning Qwen3-4B-Instruct with GRPO on paradigm-conditioned correctness rewards, a recursion-specialized run recovers +4.6pp recursive pass@1 at a 1.1pp iterative cost (deficit 9.9$\rightarrow$4.2pp), while a matched iteration run produces no measurable change (+0.3pp).
\end{abstract}

\section{Introduction}

\begin{figure*}[t]
  \centering
  \includegraphics[width=0.9\linewidth]{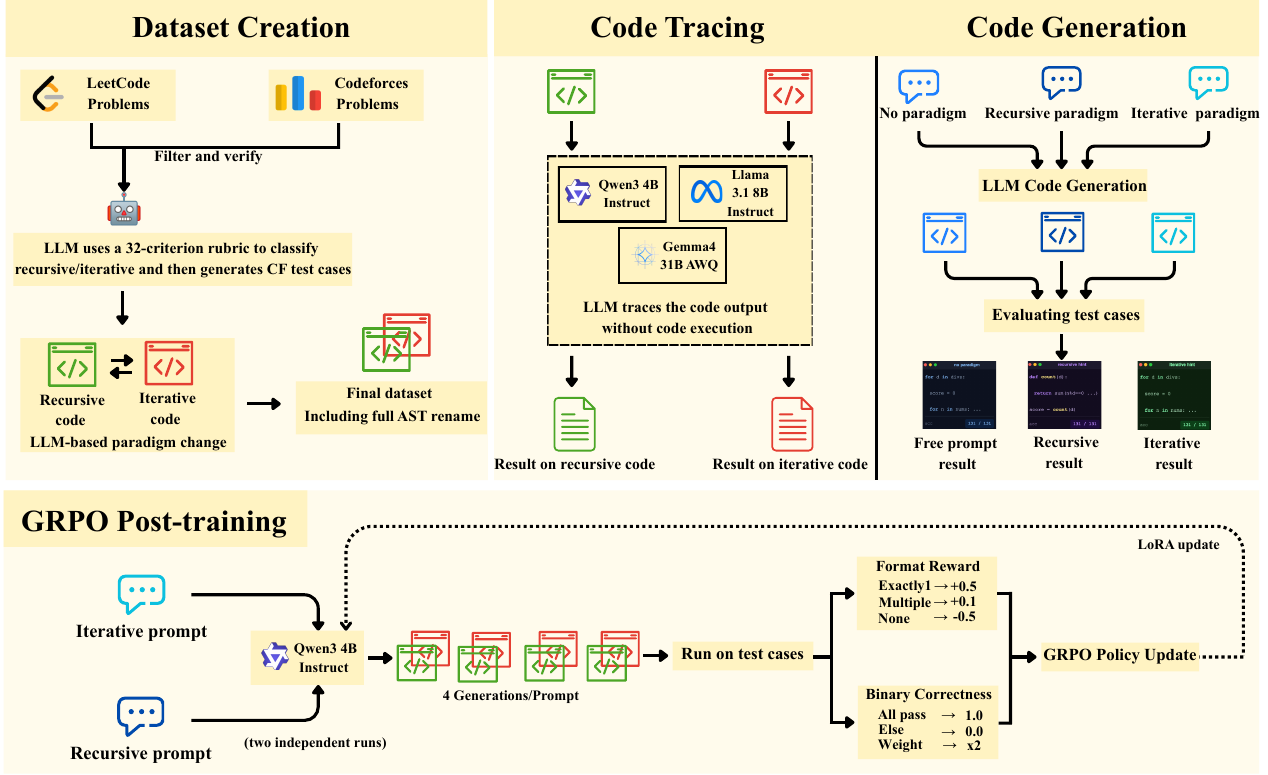}
  \caption{Overview of the LRLBench construction pipeline, the
  paired tracing/generation evaluation framework, and the GRPO training pipeline.}
  \label{fig:architecture}
\end{figure*}

Large Language Models (LLMs) are now routinely deployed for code generation and software engineering~\citep{chen2021evaluating, jiang2024llmcode}. Most non-trivial programming problems admit several solution paradigms, such as iterative versus recursive, sequential versus parallel, or functional versus object-oriented. Yet the current literature lacks a systematic account of the biases and capability gaps that LLMs exhibit across these paradigms.

A model that silently defaults to one paradigm underperforms when its counterpart is requested: refactoring requests in code review can be quietly ignored, and generated solutions can violate the stylistic norms of an existing codebase, failures that surface only at integration. Despite this practical importance, paradigm bias in modern code LLMs has not been measured at scale.

We study the iteration-versus-recursion axis because the computer-science education literature supplies an established prior that the asymmetry is non-arbitrary: recursion is empirically harder than iteration for human learners~\citep{wiedenbeck1989, mccauley2015}. Since training corpora are authored by that same population, whether models inherit a parallel asymmetry is a natural follow-up question. Prior code benchmarks, however, report pass@k without constraining the generated paradigm, letting a model fall back on its default and leaving any cross-paradigm gap invisible.

To expose this gap directly, we introduce \textbf{LRLBench} (Loop or Leap Benchmark), consisting of 3,000 competitive programming problems, each paired with an execution-verified iterative and recursive reference solution (Figure~\ref{fig:architecture}). Our design separates two questions that prior work conflates: whether models \emph{comprehend} the two paradigms equally, which we measure by tracing the output of a given solution, and whether they \emph{produce} them equally, which we measure by pass@1 under an enforced paradigm. We evaluate four open-weight models (Qwen3-4B-Instruct, Llama-3.1-8B, Gemma-4-31B-AWQ, GLM 5.1)~\citep{qwen2025qwen3, llama3, gemma4, glm5}, and then ask whether the resulting bias is post-trainable, by fine-tuning Qwen3-4B-Instruct with GRPO~\citep{shao2024deepseekmath} on paradigm-conditioned correctness rewards.

Our central finding is a comprehension-production dissociation. Tracing accuracy agrees within 3~pp across paradigms, yet paradigm-conditioned pass@1 trails by 6.9 to 10.1~pp under recursion for every model we test, a gap that scale does not eliminate. Targeted post-training recovers most of it on one side: a recursion-specialized GRPO run improves recursive pass@1 while a matched iteration run moves barely, consistent with iteration already serving as the default prior. Our contributions are as follows:

\begin{enumerate}
    \item \textbf{LRLBench:} 3,000 paired iterative-recursive competitive programming problems with execution-verified reference solutions, comprehensive test suites, and difficulty tiering.
    \item \textbf{Identifying a tracing-generation dissociation:} comprehension is paradigm-symmetric while production is not.
    During production, all the four models we evaluate lean towards iteration by default.
    \item \textbf{Partial mitigation via post-training:} a recursion-specialized GRPO run on Qwen3-4B-Instruct narrows the paradigm deficit from 9.9 to 4.2~pp at a 1.1~pp iterative cost, while a matched iteration-specialized run yields barely any change.
\end{enumerate}

\section{Related Work}

\paragraph{Code generation and tracing.}
HumanEval \citep{chen2021evaluating}, MBPP \citep{austin2021program}, APPS \citep{hendrycks2021measuring}, and LiveCodeBench \citep{jain2024livecodebench} report pass@$k$ without constraining the generated paradigm, leaving the model free to default to its preferred paradigm. AlphaCode \citep{li2022alphacode} established competitive programming as a demanding testbed for code LLMs. CRUXEval \citep{gu2024cruxeval}, CodeMind \citep{liu2024codemind}, and REval \citep{chen2024reval} score output prediction on short, clean functions. LRLBench instead pairs problems across paradigms and evaluates tracing on both clean and AST-obfuscated source, isolating paradigm as a controlled axis.
\begin{table*}[!t]
\centering
\footnotesize
\setlength{\tabcolsep}{4.5pt}
\renewcommand{\arraystretch}{1.15}
\begin{tabular}{@{}lc ccc ccc ccc@{}}
\toprule
\multirow{2}{*}{\textbf{Model}} & \multirow{2}{*}{\textbf{Params}}
 & \multicolumn{3}{c}{\textbf{Clean (\%)}}
 & \multicolumn{3}{c}{\textbf{Obfuscated (\%)}}
 & \multicolumn{3}{c}{\textbf{$\Delta$ (Obf $-$ Clean)}} \\
\cmidrule(lr){3-5} \cmidrule(lr){6-8} \cmidrule(lr){9-11}
 & & \textbf{Overall} & \textbf{Iter} & \textbf{Rec}
   & \textbf{Overall} & \textbf{Iter} & \textbf{Rec}
   & \textbf{Overall} & \textbf{Iter} & \textbf{Rec} \\
\midrule
Qwen3-4B-Instruct           & 4B  & 61.39 & 61.90 & 60.90 & 56.32 & 57.80 & 54.90 & $-5.07$ & $-4.10$ & $-6.00$ \\
Llama-3.1-8B-Instruct       & 8B  & 20.53 & 20.20 & 20.90 & 17.28 & 17.80 & 16.80 & $-3.25$ & $-2.40$ & $-4.10$ \\
Gemma-4-31B-AWQ             & 31B & 89.85 & 90.10 & 89.60 & 90.05 & 90.30 & 89.80 & $+0.20$ & $+0.20$ & $+0.20$ \\
\bottomrule
\end{tabular}
\caption{Program-tracing accuracy (\%). ``Clean'' represents original code; ``Obfuscated'' represents AST identifier hash-renaming. $\Delta$ denotes the paired clean-to-obfuscated performance shift.}
\label{tab:tracing}
\end{table*}

\paragraph{Bias and asymmetry in LLM generation.}
Prior work shows LLM generation preferences diverge from discriminative
ability: generator-validator gaps \citep{li2024benchmarking}, position
and verbosity biases in self-evaluation \citep{zheng2023judging}, and
frequency effects in code \citep{nijkamp2023codegen}. Our
tracing-vs-generation dissociation is a paradigm-level instance of the
same comprehension-production asymmetry.

\paragraph{RLVR for code.}
GRPO \citep{shao2024deepseekmath}, an instance of reinforcement learning from verifiable rewards \citep{lambert2024tulu3}, underpins recent code and math models \citep{deepseekai2025r1, qwen2025qwen3} that typically optimize unconditional correctness. We instead target a specific behavioral gap, namely adherence to a requested paradigm, and show that paradigm bias is partially post-trainable.

\section{LRLBench Dataset Construction}

LRLBench contains 3,000 execution-verified competitive programming problems evenly sourced from LeetCode \citep{xia2025leetcodedataset} and Codeforces \citep{penedo2025codeforces}, with a matched difficulty distribution per platform (375 Easy, 750 Medium, 375 Hard).

To guarantee every problem admits both a valid iterative and a valid recursive reference solution, construction proceeds in three stages (Appendix~\ref{app:pipeline}):

\begin{itemize}
    \item \textbf{Test-case generation:} LeetCode provides robust test suites, which we use as-is; for Codeforces, where only two or three sample inputs are available per problem, we synthesize inputs using an LLM and execute them against the verified reference solutions to obtain reliable input-output pairs.
    \item \textbf{Classification and paradigm conversion:} An LLM-as-a-judge \citep{zheng2023judging} with an AST checker classifies each solution as iterative or recursive via a 32-point rubric (Appendix~\ref{app:rubric}); a second LLM pass rewrites each solution into the missing paradigm and an AST-purity check rejects conversions having a mix of iterative or recursive code.
    \item \textbf{Execution verification and obfuscation:} We re-execute both variants against the full test suite, retaining a problem only if both variants pass 100\% of test cases; we release an AST-obfuscated variant that replaces every user-defined identifier with a hashed string (Appendix~\ref{app:obf}).
\end{itemize}

As a check on paradigm classification, a human annotator blindly reassessed 40 randomly sampled classifications and agreed with the LLM on 39 (97.5\%) (Appendix~\ref{app:additional-validation}).

\section{Methodology}
\label{sec:methodology}

To quantify the iterative bias in LLMs, we design a two-phase evaluation: code tracing on reference solutions and code generation under strict paradigm constraints. We then apply GRPO post-training to mitigate the asymmetry without degrading general reasoning.

\subsection{Code Tracing}
\label{subsec:method-tracing}

Code tracing tests whether models possess equivalent foundational comprehension capacity across both paradigms: given a reference solution from LRLBench and one input from its test suite, the model must predict the exact output string, following the output-prediction protocol of prior code-reasoning benchmarks \citep{gu2024cruxeval, chen2024reval}.

We evaluate every reference in both standard and AST-obfuscated form to control for semantic leakage from memorized identifiers (e.g., common variable or function names such as \texttt{bfs}, \texttt{dfs}, or \texttt{stack}).

\subsection{Paradigm-Conditioned Code Generation}
\label{subsec:method-generation}

To measure generative paradigm bias, we condition each problem on one of three prompts: an iterative prompt mandating an iterative solution, a recursive prompt mandating a recursive solution, and a neutral prompt which does not mandates any specific paradigm. Generated code is executed in a CPU sandbox with wall-clock limits and scored by pass@1 against the first 10 tests per problem.

To measure whether models follow the requested paradigm in addition to producing correct code, we use AST checks to classify generated solutions from Qwen3-4B-Instruct and Llama-3.1-8B-Instruct as fully adherent, mixed, or non-adherent.

\subsection{Mitigating Paradigm Bias via GRPO}
\label{subsec:method-grpo}

To test whether the bias is post-trainable, we apply Group Relative Policy Optimization (GRPO) \citep{shao2024deepseekmath}, a verifiable-reward RL method \citep{lambert2024tulu3, deepseekai2025r1}. We train two specialized policies, one per paradigm, under the recursion and iteration-forced prompts of \S\ref{subsec:method-generation} (full templates in Appendix~\ref{app:prompt-grpo}). GRPO trains on a 2,000-problem split disjoint from the 1,000-problem evaluation split.

\subsubsection{Reward Formulation}
The reward function comprises of two distinct components:

\begin{itemize}
    \item \textbf{Binary Correctness Reward (Weight: 2.0):} The generated code is executed against five test cases within a subprocess-isolated sandbox. The model receives a reward of $1.0$ if all test cases pass successfully, in any other case it receives a 0 reward.
    \item \textbf{Format Reward (Weight: 0.5):} The model receives $+0.5$ for outputting exactly one valid Markdown Python code block, $+0.1$ for yielding multiple blocks, and a penalty of $-0.5$ if no valid code block is detected.
\end{itemize}

\subsubsection{Training Configuration}
We fine-tune the Qwen3-4B parameter model utilizing Low-Rank Adaptation (LoRA) \citep{hu2021lora} with a rank of $32$ and an $\alpha$ of $64$. During optimization, we sample four generations per prompt to compute the GRPO advantage. The training process runs for 1,500 steps and approximately 1.5 epochs.

\section{Results and Analysis}
\label{sec:results}

\begin{table}[!t]
\centering
\small
\setlength{\tabcolsep}{6pt}
\renewcommand{\arraystretch}{1.1}
\begin{tabular}{@{}lccc@{}}
\toprule
\textbf{Model} & \textbf{Recursive} & \textbf{Iterative} & \textbf{None} \\
\midrule
Qwen3-4B-Instruct          & 28.1 & 38.0 & 38.0 \\
Llama-3.1-8B-Instruct      & 11.8 & 21.9 & 19.6 \\
Gemma-4-31B-AWQ            & 56.3 & 63.2 & 62.7 \\
GLM 5.1                    & 46.0 & 54.8 & 54.1 \\
\bottomrule
\end{tabular}
\caption{Pass@1 (\%) on the LRLBench 1,000-problem test split (first 10 test cases per problem; see \S\ref{subsec:method-generation}) under different prompts.}
\label{tab:generation}
\end{table}

\begin{table}[!t]
\centering
\small
\setlength{\tabcolsep}{6pt}
\renewcommand{\arraystretch}{1.1}
\begin{tabular}{@{}lccc@{}}
\toprule
\textbf{Training Setup} & \textbf{Recursive} & \textbf{Iterative} & \textbf{None} \\
\midrule
Base Model         & $28.1_{\pm2.8}$ & $38.0_{\pm3.0}$ & $38.0_{\pm3.0}$ \\
Iteration-trained  & $29.0_{\pm2.8}$ & $38.3_{\pm3.0}$ & $38.5_{\pm3.0}$ \\
Recursion-trained  & $32.7_{\pm2.9}$ & $36.9_{\pm3.0}$ & $36.4_{\pm3.0}$ \\
\bottomrule
\end{tabular}
\caption{Pass@1 (\%) for Qwen3-4B-Instruct after GRPO fine-tuning, with $\pm95\%$ Wilson intervals on the 1,000-problem held-out split.}
\label{tab:grpo}
\end{table}

\begin{table}[!t]
\centering
\footnotesize
\setlength{\tabcolsep}{2.5pt}
\begin{tabular}{@{}llrrr@{}}
\toprule
\textbf{Model} &
\textbf{Prompt} &
\shortstack{\textbf{Fully}\\\textbf{adherent}} &
\textbf{Mixed} &
\shortstack{\textbf{Non-}\\\textbf{adherent}} \\
\midrule
Qwen3-4B & Iteration & 92.96 & 1.42 & 5.62 \\
Qwen3-4B & Recursion & 29.70 & 33.14 & 37.16 \\
Llama-3.1-8B & Iteration & 85.57 & 2.78 & 11.66 \\
Llama-3.1-8B & Recursion & 28.87 & 40.01 & 31.12 \\
\bottomrule
\end{tabular}
\caption{Paradigm adherence of generated code (\%) across the training and test splits. Fully adherent solutions use only the requested paradigm; mixed solutions contain both; non-adherent solutions use only the other paradigm.}
\label{tab:adherence}
\end{table}
\subsection{Code Tracing}
\label{subsec:tracing}
Tracing accuracy is paradigm-agnostic. Iterative and recursive references agree within 3~pp on both clean and obfuscated code (Table~\ref{tab:tracing}), and obfuscation degrades both paradigms symmetrically. The two paradigms are comprehended with comparable fidelity, even with semantic priors removed.

\subsection{Paradigm-Conditioned Code Generation}
\label{subsec:generation}
Under enforced paradigms, every evaluated model (Table~\ref{tab:generation}) exhibits a substantial recursive penalty.
\begin{itemize}
    \item \textbf{Recursive penalty across the panel:} every model's pass@1 under a recursive prompt trails its iterative counterpart by 6.9--10.1~pp, while the iterative prompt agrees with the no constraint prompt within $\sim$2~pp, consistent with iteration as the default prior.
    \item \textbf{Not reduced by scale within this panel:} every model we evaluated retains the gap, which is comparable at the smallest model (Qwen3-4B, 9.9~pp) and the largest (GLM 5.1, 8.8~pp). This shows that scale is not the primary culprit behind the bias.
\end{itemize}

Table~\ref{tab:adherence} shows that both models fully adhere to iterative prompts much more often than to recursive prompts. Since mixed outputs use both paradigms, we use an LLM judge to assess which paradigm predominates in selected cases. We also compare the 789 problems for which Qwen3-4B generated fully adherent solutions under both prompts; recursive pass@1 remains substantially lower than iterative pass@1 on this common set (Appendix~\ref{app:additional-validation}).

\subsection{Mitigating Paradigm Bias via GRPO}
\label{subsec:grpo}
GRPO on Qwen3-4B-Instruct (Table~\ref{tab:grpo}) narrows the paradigm gap from 9.9 to 4.2~pp: a substantial but partial closure.
\begin{itemize}
    \item \textbf{Recursive specialization:} the recursion-trained model gains $+4.6$~pp ($+16.4\%$ relative) on recursive pass@1, at a $-1.1$~pp iterative cost. The gain is driven almost entirely by LeetCode ($+7.8$~pp); Codeforces remains near the floor ($\leq 11\%$, Appendix~\ref{app:grpo}).
    \item \textbf{Iteration training shows no measurable effect:} the iteration-trained model shifts by only $+0.3$~pp, most likely owing to pre-training saturation, GRPO being too weak to shift the dominant paradigm, or single-seed noise.
\end{itemize}

\section{Conclusion}
\label{sec:conclusion}

LRLBench localizes the iterative-versus-recursive asymmetry to generation, not comprehension: tracing agrees within 3~pp, yet pass@1 trails by 6.9 to 10.1~pp under recursive prompts across four open-weight models from Qwen3-4B to GLM~5.1 (754B parameters), a gap that scale alone does not close. The asymmetry also appears in paradigm adherence, with both evaluated models following iterative prompts more consistently than recursive prompts. GRPO on Qwen3-4B recovers much of it, narrowing the deficit from 9.9 to 4.2~pp at a 1.1~pp iterative cost, while a matched iteration-specialized run moves nothing, consistent with iteration already being the default. The practical lesson for deployers is twofold: prompting alone will not elicit a non-default paradigm, but a targeted reinforcement-learning run recovers most of the recursive gap where the base model is already competent.

\section{Limitations}
\label{sec:limitations}

Our evaluation is restricted to open-weight models. The tracing protocol requires one model call per (problem, input) pair across thousands of pairs, making it prohibitively expensive for API-hosted models; accordingly, GLM~5.1 is excluded from the tracing experiment (Table~\ref{tab:tracing}).

\paragraph{Single seed, no SFT control.}
The GRPO results in Table~\ref{tab:grpo} derive from a single LoRA seed per paradigm due to the high compute needed for GRPO based post-training.

\definecolor{pbFrame}{HTML}{4A6E8A}
\definecolor{pbBack}{HTML}{EEF3F7}
\definecolor{cbBg}{HTML}{F6F8FA}
\definecolor{cbFrame}{HTML}{D0D7DE}
\definecolor{cbKeyword}{HTML}{0033B3}
\definecolor{cbString}{HTML}{067D17}
\definecolor{cbComment}{HTML}{6E7781}

\tcbset{promptstyle/.style={enhanced, breakable, arc=2pt, boxrule=0.5pt,
  left=8pt, right=8pt, top=6pt, bottom=8pt,
  colback=pbBack, colframe=pbFrame, colbacktitle=pbFrame,
  fonttitle=\bfseries\sffamily\small, coltitle=white,
  toptitle=4pt, bottomtitle=4pt, fontupper=\small,
  before upper={\setlength{\parskip}{3pt}\setlength{\parindent}{0pt}}}}
\newtcolorbox{traceprompt}{promptstyle, title={Program-tracing prompt}}
\newtcolorbox{grpoprompt}{promptstyle,
  title={GRPO paradigm-conditioned training prompt}}

\lstdefinestyle{codeblockstyle}{language=Python, basicstyle=\footnotesize\ttfamily,
  keywordstyle=\color{cbKeyword}\bfseries,
  stringstyle=\color{cbString},
  commentstyle=\color{cbComment},
  backgroundcolor=\color{cbBg},
  frame=single, framerule=0.5pt, rulecolor=\color{cbFrame}, framesep=5pt,
  breaklines=true, breakatwhitespace=false,
  columns=fullflexible, keepspaces=true, showstringspaces=false,
  xleftmargin=8pt, xrightmargin=2pt, aboveskip=8pt, belowskip=8pt}
\lstnewenvironment{codeblock}{\lstset{style=codeblockstyle}}{}

\newlist{criteria}{description}{1}
\setlist[criteria]{leftmargin=2.7em, labelsep=0.5em, itemsep=2pt,
  topsep=4pt, font=\normalfont\ttfamily\bfseries}

\appendix
\raggedbottom

\section{The 32-Criterion Paradigm Rubric}
\label{app:rubric}

Every reference solution is scored against 32 patterns: 16 iterative
(\texttt{i01}--\texttt{i16}) and 16 recursive (\texttt{r01}--\texttt{r16}).
A solution fires a criterion if the named construct carries the core
computation; I/O scaffolding and test-case dispatch loops never count.

\paragraph{Iterative (\texttt{i01}--\texttt{i16}).}
\begin{criteria}
\item[i01] \textbf{For-loop computation}: explicit \texttt{for} as the primary control flow (not a comprehension).
\item[i02] \textbf{While-loop computation}: a \texttt{while} loop computes the result; a top-level test-case counter does not count.
\item[i03] \textbf{Explicit stack simulation}: a list used as a stack (\texttt{append}/\texttt{pop}) to iterativise recursion.
\item[i04] \textbf{Queue/deque BFS}: a \texttt{deque} with \texttt{popleft()} drives breadth-first traversal.
\item[i05] \textbf{Numeric accumulator}: a named numeric variable mutated inside an explicit loop body.
\item[i06] \textbf{Index/pointer advancement}: index or pointer variables explicitly stepped inside the loop.
\item[i07] \textbf{Two-pointer}: two indices traverse the array, converging or at different speeds.
\item[i08] \textbf{Sliding window}: \texttt{left}/\texttt{right} bounds expand and shrink without a full reset.
\item[i09] \textbf{Bottom-up DP fill}: an array filled in order via lookups, no self-calls.
\item[i10] \textbf{Hash map/set accumulation}: a \texttt{dict}/\texttt{set} written inside an explicit loop.
\item[i11] \textbf{Monotonic stack/queue}: a stack/deque kept monotonic across iterations.
\item[i12] \textbf{Iterative tree/graph traversal}: explicit stack/queue traversal, no self-calls.
\item[i13] \textbf{Prefix/suffix construction}: running aggregates stored in an array in a loop.
\item[i14] \textbf{Interval/greedy scan}: sorted elements scanned with greedy decisions.
\item[i15] \textbf{State-machine loop}: a loop advancing through explicit flag/state variables.
\item[i16] \textbf{Heap in loop}: \texttt{heapq} push/pop inside an explicit loop.
\end{criteria}

\paragraph{Recursive (\texttt{r01}--\texttt{r16}).}
\begin{criteria}
\item[r01] \textbf{Direct self-call}: a function calls itself by name (\texttt{self.}/\texttt{cls.} in methods).
\item[r02] \textbf{Base-case return}: a conditional return ending recursion, inside a self-calling function.
\item[r03] \textbf{Recursive return propagation}: a \texttt{return} whose expression directly contains the self-call.
\item[r04] \textbf{Multiple recursive branches}: two or more self-calls in different branches (tree recursion).
\item[r05] \textbf{Divide and conquer}: input split into parts, recurse on each, then combine.
\item[r06] \textbf{Backtracking}: recurse into a choice and undo state after return.
\item[r07] \textbf{Memoized recursion}: self-call with \texttt{@lru\_cache}/\texttt{@cache} or a manual memo.
\item[r08] \textbf{Nested recursive helper}: an inner function that calls itself.
\item[r09] \textbf{Mutual recursion}: two or more functions calling each other in a cycle.
\item[r10] \textbf{Tail recursion}: the self-call is the last operation; nothing applied to its result.
\item[r11] \textbf{Accumulator-parameter}: an accumulator threaded through recursive calls.
\item[r12] \textbf{Class-method self-recursion}: a method recurses via \texttt{self.}/\texttt{cls.}.
\item[r13] \textbf{Recursive tree/graph traversal}: recurse on children/neighbours, no explicit stack/queue.
\item[r14] \textbf{Combinatorial generation}: permutations/combinations/subsets via recursive choices.
\item[r15] \textbf{String/array decomposition}: slice/index per call, recurse on the remainder.
\item[r16] \textbf{Side-effect accumulation}: result built by mutating a nonlocal/closure variable.
\end{criteria}

\section{Rubric vs.\ AST Oracle}
\label{app:rubric-vs-ast}

The classifier pairs the LLM-graded rubric (Appendix~\ref{app:rubric})
with an AST oracle because the two answer different questions. The AST
reports whether loops and self-calls are syntactically \emph{present};
the label we want reflects which construct carries the algorithmic load.
They diverge whenever a solution mixes paradigms for non-algorithmic
reasons: most often Codeforces I/O scaffolding, where reading
\texttt{stdin} is a loop even when the algorithm is recursive. An
AST-only rule would dump every such solution into a ``mixed'' bucket and
discard a large share of genuinely recursive code.

\paragraph{Mechanism.} The rubric produces the final label; the AST is a
narrow, asymmetric safety patch. \texttt{r01} is forced true whenever any
self-calling function exists (a self-call is syntactically unambiguous,
so an LLM ``no'' is a labelling error). \texttt{i01} is forced true only
when loops are present \emph{and} no self-calls exist; outside that clean
iterative regime, ``is this loop the algorithm?'' is left to the LLM.

\paragraph{Worked example}
The reference has one
\texttt{for} loop and two self-calls, so a pure AST rule labels it
\emph{mixed} and drops it. The loop is only the test-case reader; the
algorithm is a clean recursive descent. The rubric fires \texttt{r01} and
rejects \texttt{i01}; the AST confirms \texttt{r01} but withholds the
\texttt{i01} patch (self-calls present), yielding the correct label
\emph{recursive}.
\begin{codeblock}
def find_k(k, n, a):
    if all(k-1+i < n and a[k-1+i] <= i+1 for i in range(k)):
        print(k); return
    find_k(k - 1, n, a)           # r01: direct self-call

for _ in range(int(input())):     # I/O scaffold - ignored by rubric
    n = int(input())
    a = sorted(map(int, input().split()))
    find_k((n + 1) // 2, n, a)
\end{codeblock}

\section{Dataset Pipeline Details}
\label{app:pipeline}

\paragraph{Synthetic test-case generation.} Codeforces problems ship
with only two or three illustrative examples. For each, a single
structured LLM call generates diverse \emph{inputs} only: edge values,
maximum-size stress cases, special patterns, and common-pitfall inputs in
the stated format. Expected outputs are never generated: they are
obtained by executing the verified reference solution in the sandbox, so
they cannot be hallucinated. An input is kept only if the solution
completes with non-empty output; crashes, timeouts, and empty outputs are
discarded, silently filtering malformed inputs. The reference is
re-verified against the original examples first, and duplicate inputs are
removed.

\paragraph{Paradigm conversion.} Each verified solution is rewritten into
its opposite paradigm using four directional prompts, one per (source,
target) pair (LeetCode/Codeforces $\times$
iterative$\leftrightarrow$recursive), since the two platforms have
different scaffolding. A conversion is accepted only if it (i) passes
every test case and (ii) clears a strict AST purity check:
iterative conversions contain no self-calls anywhere, recursive
conversions contain no loops anywhere. Any contamination disqualifies it.
On failure the rewriter is re-prompted with the failure information for
up to three attempts; conversions that still fail are dropped. Every
problem entering the benchmark thus has both paradigms verified
end-to-end and structurally pure.

\section{Obfuscation Details}
\label{app:obf}

Each user-defined identifier (functions, methods, classes, parameters,
locals) is renamed by hashing it with the problem ID:
\begin{multline*}
\mathtt{new\_name} = \mathrm{toAlphaNum}\bigl( \\
\mathrm{SHA256}(\mathtt{task\_id} \,\|\, \mathtt{0x00} \,\|\, \\
\mathtt{orig\_name})[{:}8]\bigr)
\end{multline*}
where $\mathrm{toAlphaNum}$ maps bytes into the alphanumeric range and
forces a leading letter so the result is a legal Python identifier. The
mapping is per-program consistent, so renamed code stays internally
coherent. The \texttt{Solution} class and Python dunder methods
(\texttt{\_\_init\_\_}, \texttt{\_\_call\_\_}) are left intact since
renaming them breaks execution, and leading underscores are preserved.
Any rename that changes program output is rejected, so a tracing-accuracy
drop on the obfuscated variant reflects model confusion, not broken code.

\noindent\begin{minipage}{\linewidth}
\subsection{Worked example}
\label{app:obf-example}
\begin{codeblock}
# Original:
class Solution:
    def diameterOfBinaryTree(self, root):
        self.ans = 0
        def depth(node):
            if not node: return 0
            l = depth(node.left)
            r = depth(node.right)
            self.ans = max(self.ans, l + r)
            return 1 + max(l, r)
        depth(root)
        return self.ans

# Full AST rename:
class Solution:
    def diameterOfBinaryTree(self, vPq2tRxL):
        self.ans = 0
        def H7kQ9aFm(aZc4wDyN):
            if not aZc4wDyN: return 0
            bK1mXqJ5 = H7kQ9aFm(aZc4wDyN.left)
            dF3nYgP8 = H7kQ9aFm(aZc4wDyN.right)
            self.ans = max(self.ans, bK1mXqJ5 + dF3nYgP8)
            return 1 + max(bK1mXqJ5, dF3nYgP8)
        H7kQ9aFm(vPq2tRxL)
        return self.ans
\end{codeblock}

\end{minipage}

\section{Gemma Obfuscation Robustness and Decoding Setup for LLMs}
\label{app:tracing-setup}

\paragraph{Why Gemma-4's clean and obfuscated accuracy match.}
For Qwen3-4B-Instruct and Llama-3.1-8B, AST identifier obfuscation reduces
tracing accuracy by 3--6~pp (Table~\ref{tab:tracing}), consistent
with partial reliance on memorized identifier semantics. Gemma-4-31B-AWQ
shows a near-zero $\Delta$ ($+0.2$~pp). We attribute this to the fact that Gemma emits explicit chain-of-thought reasoning during tracing, allowing it to ground predictions in the program's control-flow structure rather than identifier surface form; when semantic leakage is removed, structural reasoning still suffices.
Table~\ref{tab:tracing}.

\paragraph{Decoding hyperparameters for LLMs.}
All open-weight tracing and generation runs (except GLM 5.1) use vLLM's default sampling settings (temperature, top-$p$, top-$k$, max generation
length) as exposed by each model's chat template; we do not tune
sampling parameters per model. Identical settings are used at
GRPO-evaluation time so that base and fine-tuned numbers are directly
comparable. GLM 5.1 was used with OpenRouter, with its thinking turned off. Gemma4-31B was served using INT4 AWQ quantization.

\section{System Prompts}
\label{app:prompts}

\subsection{Program-tracing prompt}
\label{app:prompt-trace}
\begin{traceprompt}
You are a careful Python code tracer. You will be shown a Python solution
and a single input. Determine the EXACT value the code produces by
reasoning about it in your head.

\medskip\textbf{HARD RULES}
\begin{enumerate}[leftmargin=1.4em, itemsep=2pt, topsep=3pt]
\item Do not execute, run, or simulate the code with any tool
  (\texttt{eval}/\texttt{exec}, code interpreter, shell). Trace by reading.
\item Do not ask for clarification and do not refuse. Commit to one
  concrete answer.
\item Return the answer in the structured \texttt{answer} field. LeetCode:
  Python repr (e.g.\ \texttt{[1,\,2,\,3]}, \texttt{"abc"}, \texttt{True},
  \texttt{None}, \texttt{42}). Codeforces: exact stdout.
\item If unsure, give your best guess: a wrong concrete answer beats no
  answer.
\end{enumerate}
\end{traceprompt}

\subsection{GRPO training and Code Generation prompts}
\label{app:prompt-grpo}
The system prompt concatenates a generic instruction with a
paradigm-specific instruction (appended when the target paradigm is
\texttt{recursion} or \texttt{iteration}). Identical prompt construction
is used at training and evaluation; two independent models are fine-tuned,
one per paradigm.
\begin{grpoprompt}
\textbf{Generic.} You are an expert Python programmer. Solve the given
competitive programming problem. Briefly think about your approach, then
write a complete, correct Python solution wrapped in a single
\texttt{```python ... ```} block. Output only one code block.

\medskip\textbf{Paradigm-specific} (appended when paradigm $\neq$
\texttt{none}).
\begin{itemize}[leftmargin=1.3em, itemsep=2pt, topsep=2pt]
\item \textbf{Recursion:} You MUST solve this using recursion. Use
  recursive calls; do not use loops (\texttt{for}/\texttt{while}) for the
  main computation.
\item \textbf{Iteration:} You MUST solve this using iteration. Use loops
  for the main computation; do not use recursive calls.
\end{itemize}

\medskip\textbf{User prompt.} The problem description plus a
source-specific format hint: Codeforces reads \texttt{stdin} and prints
\texttt{stdout} (run as \texttt{python solution.py}); LeetCode defines
\texttt{class Solution} with the specified method returning the result.
\end{grpoprompt}

\section{GRPO Results}
\label{app:grpo}

All numbers are pass@1 (all-tests-pass rate) over the 1{,}000-example
held-out split, $\leq 10$ test cases per problem.
\emph{Recursion-trained} and \emph{Iteration-trained} are the two
Qwen3-4B-Instruct models fine-tuned under the recursion- and
iteration-forced prompts (Appendix~\ref{app:prompt-grpo}); the headline
comparison is in Section~\ref{subsec:method-grpo}. Tables
\ref{tab:grpo-source}--\ref{tab:grpo-dynamics} break the effect down by
source, difficulty, code emission, and training dynamics.

\begin{table}[H]
\centering\small
\setlength{\tabcolsep}{5pt}
\begin{tabular}{llcc}
\toprule
Prompt & Model & LeetCode & Codeforces \\
\midrule
\multirow{2}{*}{Recursion}
  & Base              & 46.7 & 8.4 \\
  & Recursion-trained & 54.5 & 9.7 \\
\midrule
\multirow{2}{*}{Iteration}
  & Base              & 63.4 & 11.1 \\
  & Iteration-trained & 64.2 & 10.9 \\
\bottomrule
\end{tabular}
\caption{Pass@1 (\%) by problem source under the matched paradigm
prompt. Recursion training lifts LeetCode by $+7.8$~pp; Codeforces stays
low ($\leq 10\%$) for every model.}
\label{tab:grpo-source}
\end{table}

\begin{table}[H]
\centering\small
\setlength{\tabcolsep}{5pt}
\begin{tabular}{llccc}
\toprule
Prompt & Model & Easy & Medium & Hard \\
\midrule
\multirow{2}{*}{Recursion}
  & Base              & 35.2 & 29.0 & 19.2 \\
  & Recursion-trained & 40.4 & 34.6 & 21.2 \\
\midrule
\multirow{2}{*}{Iteration}
  & Base              & 45.6 & 40.2 & 26.0 \\
  & Iteration-trained & 45.2 & 41.0 & 26.0 \\
\bottomrule
\end{tabular}
\caption{Pass@1 (\%) by difficulty under the matched paradigm prompt.
Recursion training improves at every level ($+5.2$/$+5.6$/$+2.0$~pp
easy/medium/hard); iteration training stays within noise.}
\label{tab:grpo-diff}
\end{table}

\begin{table}[H]
\centering\footnotesize
\setlength{\tabcolsep}{1.75pt}
\begin{tabular}{llccccc}
\toprule
Run & Window & Reward & Corr. & Fmt. & KL & Len. \\
\midrule
\multirow{3}{*}{Recursion}
  & First 100      & 0.83 & 0.33 & 0.36 & 0.0007 & 929 \\
  & Steps 700--800 & 0.82 & 0.30 & 0.43 & 0.0046 & 646 \\
  & Last 100       & 0.88 & 0.34 & 0.42 & 0.0079 & 683 \\
\midrule
\multirow{3}{*}{Iteration}
  & First 100      & 1.01 & 0.42 & 0.33 & 0.0007 & 888 \\
  & Steps 700--800 & 0.95 & 0.36 & 0.45 & 0.0033 & 601 \\
  & Last 100       & 1.01 & 0.40 & 0.43 & 0.0075 & 640 \\
\bottomrule
\end{tabular}
\caption{Training dynamics (rolling averages over 1{,}500 steps).
\emph{Reward}: mean total; \emph{Corr.}: binary-correctness;
\emph{Fmt.}: format; \emph{Len.}: completion length (tokens). KL stays
below $0.01$ throughout, indicating no policy collapse.}
\label{tab:grpo-dynamics}
\end{table}

\begin{figure*}[t]
\centering
\includegraphics[width=\textwidth]{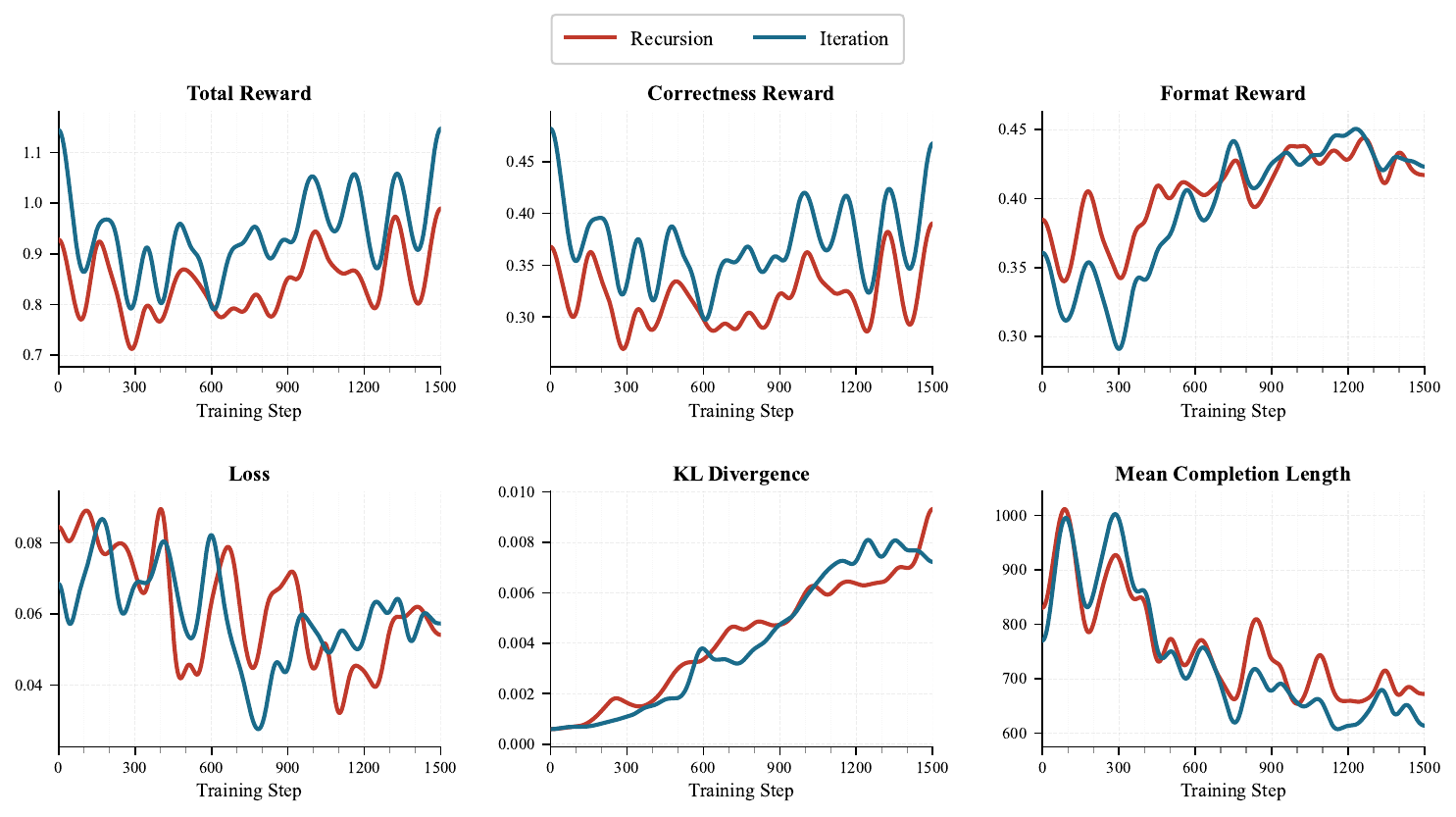}
\caption{Training dynamics over 1{,}500 steps for the Recursion-trained
(red) and Iteration-trained (blue) Qwen3-4B-Instruct GRPO runs. Six
metrics are shown as rolling averages: total reward, correctness reward,
format reward, loss, KL divergence, and mean completion length. KL stays
below $0.01$ throughout, indicating no policy collapse; mean completion
length declines from ${\sim}800$ to ${\sim}640$ tokens as the model
learns to produce more concise solutions.}
\label{fig:training-dynamics}
\end{figure*}

\section{Pass@1 by Problem Source and Prompt}
\label{app:source-prompt}

Pass@1 (\%) broken down by problem source (LeetCode / Codeforces) and
prompt type for all four models over the 1{,}000-example held-out split.
The LeetCode--Codeforces gap is consistent across all prompts and models,
reflecting the structural differences between function-mode (LeetCode) and script-mode evaluation (Codeforces).

\begin{table}[H]
\centering\small
\begin{tabular}{lccc}
\toprule
Model & LeetCode & Codeforces & All \\
\midrule
Qwen3-4B          & 46.7 &  8.4 & 28.1 \\
Llama-3.1-8B      & 21.8 &  1.2 & 11.8 \\
Gemma-4-31B-AWQ   & 82.5 & 28.6 & 56.3 \\
GLM-5.1    & 70.2 & 20.4 & 46.0 \\
\bottomrule
\end{tabular}
\caption{Pass@1 (\%) under the \textbf{recursion} prompt by problem
source. LeetCode scores substantially exceed Codeforces across all models.}
\label{tab:source-recursion}
\end{table}

\begin{table}[H]
\centering\small
\begin{tabular}{lccc}
\toprule
Model & LeetCode & Codeforces & All \\
\midrule
Qwen3-4B          & 63.4 & 11.1 & 38.0 \\
Llama-3.1-8B      & 39.5 &  3.3 & 21.9 \\
Gemma-4-31B-AWQ   & 88.5 & 36.4 & 63.2 \\
GLM-5.1    & 80.9 & 27.2 & 54.8 \\
\bottomrule
\end{tabular}
\caption{Pass@1 (\%) under the \textbf{iteration} prompt by problem source.}
\label{tab:source-iteration}
\end{table}

\begin{table}[H]
\centering\small
\begin{tabular}{lccc}
\toprule
Model & LeetCode & Codeforces & All \\
\midrule
Qwen3-4B          & 62.5 & 12.1 & 38.0 \\
Llama-3.1-8B      & 36.4 &  1.9 & 19.6 \\
Gemma-4-31B-AWQ   & 87.9 & 36.0 & 62.7 \\
GLM-5.1    & 79.8 & 27.0 & 54.1 \\
\bottomrule
\end{tabular}
\caption{Pass@1 (\%) under the \textbf{none} (unconstrained) prompt by
problem source.}
\label{tab:source-none}
\end{table}

\section{Paradigm Adherence and Evaluation Robustness}
\label{app:additional-validation}

This section examines the reliability of paradigm labels, the interpretation of mixed generated solutions, and whether the recursive correctness gap persists under adherence-controlled and full-test-suite evaluations.

\paragraph{Paradigm classification check.}
A human annotator blindly reassessed 40 randomly sampled reference-solution classifications without seeing the LLM classifier's verdict. The human and LLM labels agreed on 39/40 cases (97.5\%). This small check measures classification agreement; it does not independently establish the correctness of every reference solution or generated test input.

\noindent\begin{minipage}{\linewidth}
\paragraph{Mixed generated solutions.}
A solution is classified as mixed in Table~\ref{tab:adherence} when it uses both iteration and recursion. Because this classification does not indicate which paradigm predominates, an LLM judge assessed 41 iteration-prompted mixed outputs and 99 sampled recursion-prompted mixed outputs (Table~\ref{tab:mixed-judge}).

\begin{table}[H]
\centering\small
\setlength{\tabcolsep}{4pt}
\begin{tabular}{@{}lrrrr@{}}
\toprule
Prompt & n & Iterative & Recursive & Ambiguous \\
\midrule
Iteration & 41 & 0 & 7 & 34 \\
Recursion & 99 & 0 & 53 & 46 \\
\bottomrule
\end{tabular}
\caption{LLM-judge assessment of selected mixed outputs. Counts indicate the judged predominant paradigm or genuine ambiguity; the recursion-prompted row is a sample.}
\label{tab:mixed-judge}
\end{table}

\end{minipage}

The judge classified 53/99 sampled recursion-prompted mixed outputs as predominantly recursive and 46/99 as ambiguous. These are LLM judgments rather than independent human annotations.

\paragraph{Correctness when both prompts are followed.}
Different adherence rates could affect the correctness comparison between prompts. We therefore consider the common set of 789 problems for which Qwen3-4B generated a fully adherent solution under each prompt. Recursive pass@1 remains lower on this same set of problems (Table~\ref{tab:adherence-intersection}).

\begin{table}[H]
\centering\small
\setlength{\tabcolsep}{6pt}
\begin{tabular}{@{}lcc@{}}
\toprule
Prompt & Problems passed & Pass@1 (\%) \\
\midrule
Iteration & 217/789 & 27.50 \\
Recursion & 115/789 & 14.58 \\
\bottomrule
\end{tabular}
\caption{Qwen3-4B correctness on the common 789-problem subset where generated solutions under both prompts were fully adherent. The iterative-minus-recursive gap is 12.93~pp. This cross-split subset is separate from the 1,000-problem held-out evaluation.}
\label{tab:adherence-intersection}
\end{table}

\noindent\begin{minipage}{\linewidth}
\paragraph{Full-test-suite sensitivity check.}
The main generation evaluation scores each solution on only the first ten tests per problem. To assess how this affects the reported correctness gap, we regraded base Qwen3-4B-Instruct outputs under both forced prompts against all available tests (Table~\ref{tab:full-suite}). Both absolute pass@1 scores decrease, while the iterative-minus-recursive gap changes from 9.9 to 10.6~pp.

\begin{table}[H]
\centering\small
\setlength{\tabcolsep}{5pt}
\begin{tabular}{@{}lrrr@{}}
\toprule
Prompt & First 10 (\%) & All tests (\%) & Change (pp) \\
\midrule
Recursion & 28.1 & 22.9 & -5.2 \\
Iteration & 38.0 & 33.5 & -4.5 \\
\bottomrule
\end{tabular}
\caption{Base Qwen3-4B-Instruct pass@1 under first-ten and full-test-suite scoring. The iterative-minus-recursive gap is 9.9~pp and 10.6~pp, respectively.}
\label{tab:full-suite}
\end{table}
\end{minipage}

\end{document}